\documentclass[10pt,letterpaper,twocolumn]{article}
\usepackage[margin=0.75in,top=0.9in,bottom=0.9in,columnsep=0.3in]{geometry}
\usepackage[T1]{fontenc}
\usepackage[utf8]{inputenc}
\usepackage{times}
\usepackage{mathptmx}
\usepackage{microtype}
\usepackage{amsmath,amssymb}
\usepackage{graphicx}
\graphicspath{{figures/}}
\usepackage{booktabs,tabularx,array}
\usepackage{xcolor}
\definecolor{perf20}{HTML}{F2F7F7}
\definecolor{perf35}{HTML}{DFECEC}
\definecolor{perf55}{HTML}{C2DCDD}
\definecolor{perf75}{HTML}{9CC6C7}

\usepackage[round]{natbib}
\usepackage{xurl}
\usepackage{caption}
\usepackage{subcaption}
\usepackage{enumitem}
\usepackage{placeins}
\usepackage{ora-paper}
\newcommand{\tool}[1]{\texttt{#1}}
\newcommand{\model}[1]{\mbox{#1}}

\newcolumntype{Y}{>{\raggedright\arraybackslash}X}

\setlist{nosep,leftmargin=*}
\renewcommand{\orashorttitle}{\ora{}: Scaffolding and Action Abstraction for Open Robot-Use Agents}

\begin{document}
\twocolumn[{\oratitle{\ora{}: A Controlled Study of Scaffolding and Action Abstraction \\ for Open Robot-Use Agents}
  {Yuanbo Yang$^{1*}$ \quad Yulun Wu$^{1*}$ \quad Shaoxiong Duan$^{1*}$ \quad Quanquan Peng$^{1*}$ \quad Junda Chen$^{1}$ \quad Yi Sun$^{1}$ \\[2pt]
   Siyi Chen$^{2}$ \quad Zhaoning Wang$^{2}$ \quad Yu-Yang Qian$^{1}$ \quad Jun Gao$^{2}$ \quad Hao Zhang$^{1}$}
  {$^{1}$UC San Diego \quad $^{2}$University of Michigan \\[3pt] Project: \href{https://fastrua.ai/ora}{\texttt{fastrua.ai/ORA}} \qquad Code: \href{https://github.com/fast-rua/ORA}{\texttt{github.com/fast-rua/ORA}}}
\begin{center}
\includegraphics[width=\linewidth]{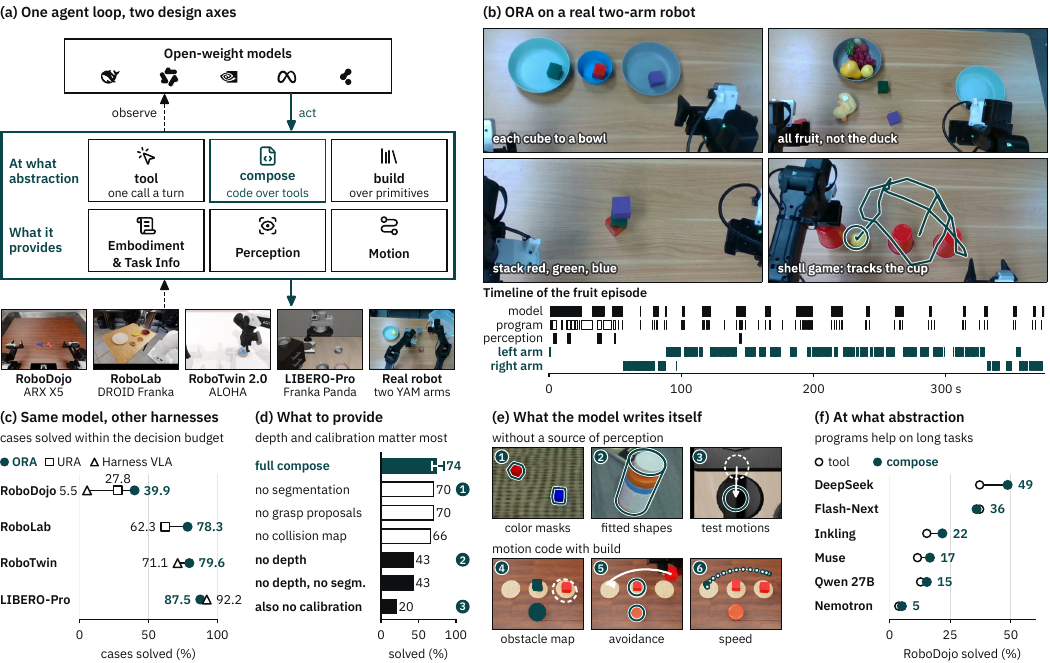}
\captionsetup{type=figure}
\caption{\textbf{What should a robot harness provide, and at what action abstraction?} \emph{(a)}~\ora{} connects open-weight models to four simulated robots and a real one, with variable support and action interface. \emph{(b)}~Four completed tasks on the real robot and the timeline of one. \emph{(c)}~Share of cases solved within the decision budget by \ora{}, Uni-Robot-Agent (URA), and Harness VLA with the same model, \model{DeepSeek-V4.1-Flash}. \emph{(d)}~Share of cases solved when parts of the support are removed. Depth and camera calibration have the largest effect; the whisker shows the range of three runs. \emph{(e)}~Code that the model writes itself. Without a source of perception, it finds blocks by color~(1), fits a cylinder to the outline of a bottle~(2), or moves the arm and measures how a stove knob shifts in the image~(3). With \texttt{build}, it writes its own motion code: a map of the obstacles without the block to grasp~(4), a check that keeps the held block away from other objects~(5), and a speed that drops before the block is placed, drawn as positions at equal times~(6). \emph{(f)}~Share of RoboDojo cases solved by six open models with single tool calls (\texttt{tool}) and with short programs (\texttt{compose}); the cases differ from those in (c).}
\label{fig:teaser}
\end{center}
\vspace{2pt}}]
\thispagestyle{orafirst}
{\expandafter\def\csname Hy@footnote@currentHref\endcsname{title-note}\renewcommand{\thefootnote}{}\footnotetext{\hspace*{-1.8em}$^{*}$Equal contribution.}}

\begin{abstract}
Robot-use agents let general language models control robots through code and tool calls, without robot-specific training. Their success depends on both the model and the harness around it, yet it remains unclear what open-weight models need from a harness. We present \ora{}, an open and modular robot-use harness, and study what the harness should provide and at what level of abstraction the model should act. We find that open models need calibrated 3D measurements, but can process them with their own code when perception tools are missing. They act best through short programs over tools, whereas a frontier model performs similarly with every interface. Their success is closely related to agentic coding rather than to visual question answering, as manipulation relies on writing, running, and repairing programs. With \ora{}, an open-weight model solves 40\% of the cases on RoboDojo within its decision budget, 80\% on RoboTwin~2.0, and 88\% on LIBERO-Pro, and uses substantially fewer tokens than with an existing harness. Without additional training, it also controls a physical two-arm robot, where it again writes its own perception code and recovers from failed grasps. Our results suggest that an open model with reliable 3D sensing and the freedom to program can already act as a robot-use agent, and that advances in agentic coding should carry over to robots.
\end{abstract}

\section{Introduction}
\label{sec:intro}

Coding agents~\citep{sweagent,claudecode} and computer-use agents~\citep{claude-cu,cua,opencua} complete long-horizon tasks in a simple loop~\citep{react} that alternates between observing, reasoning, and acting through tool calls. Most robot policies take a different path: vision-language-action (VLA) models~\citep{rt2,openvla,openpi} and world-action models (WAMs)~\citep{dreamzero,gigaworld} map camera images directly to robot actions and are trained on large sets of demonstrations~\citep{aloha,umi,egomimic}. They are effective within their training distribution, but new tasks, longer horizons, or other robots typically require new data. An alternative is to keep a general language model in the control loop as a \emph{robot-use agent} (RUA)~\citep{isola,robodojo}, which drives a manipulator through reasoning, code, and tool calls.

Frontier models such as \model{GPT-6-Astra} can already do this without robot-specific training~\citep{gpt6astra,astra-robodojo}, while open-weight models do not yet reach the same level: on the RoboDojo leaderboard, \model{DeepSeek-V4.1-Flash} solves 1.9\% of the episodes and \model{GPT-6-Astra} 22.5\%~\citep{robodojo-lb}. Closing this gap with an open-weight model (\emph{open model} for short) would give robots a model that runs locally, where latency matters~\citep{roboclock,ruabench}, and give researchers one whose reasoning they can inspect and whose results they can reproduce.

A better model is not the only way to close it. An agent that sees images and writes text has to estimate metric 3D positions and plan collision-free motions, and both are difficult to do in text. The system between the model and the robot, the \emph{harness}, can take over this work without changing the model~\citep{rpent,unirobotagent,manipisa}, and for long tasks its design can matter more than the choice of model~\citep{stop-comparing-harness}.

Existing harnesses explore different combinations of perception tools, motion planners, and action interfaces, and controlled studies have provided insights for frontier models~\citep{justrua,pyrua}. What an open-weight model needs from a harness, and what it can do itself, remains an open question. The answer also informs post-training~\citep{pear,agenticroborl,captain}, since it indicates which capabilities a model still has to acquire.

We study this question with \textbf{\ora{}} (\textbf{O}pen \textbf{R}obot-Use \textbf{A}gents), an open harness built on a ReAct-style coding loop~\citep{react,pi}, in which each part can be exchanged while the others stay the same (Figure~\ref{fig:teaser}a). We ask \emph{what the harness should provide}, and \emph{at what level of abstraction the model should act}. An open model can write much of its own perception and motion code (Figure~\ref{fig:teaser}e), but it cannot replace measurements that it does not receive (Figure~\ref{fig:teaser}d). It acts best when a short program covers a complete subtask (Figure~\ref{fig:teaser}f). The ability to write such programs, and to repair them after a failure, separates strong from weak models more clearly than visual question answering does.

Our contributions are:
\begin{enumerate}
\item \textbf{\ora{}}, an open and modular harness for simulated and real robots, with which an open-weight model performs competitively at a low token cost (Figure~\ref{fig:teaser}b, c; Sections~\ref{sec:method}, \ref{sec:exp}, and~\ref{sec:real}).
\item \textbf{A controlled study} of the content and the abstraction of the scaffolding for open models (Sections~\ref{sec:substrate} and~\ref{sec:scaffolding}).
\item \textbf{An analysis of six open models} that relates success on robots to agentic coding and to recovery from failures (Section~\ref{sec:models}).
\end{enumerate}

\section{Related Work}
\label{sec:rw}

\begin{figure*}[!t]\centering\includegraphics[width=\linewidth]{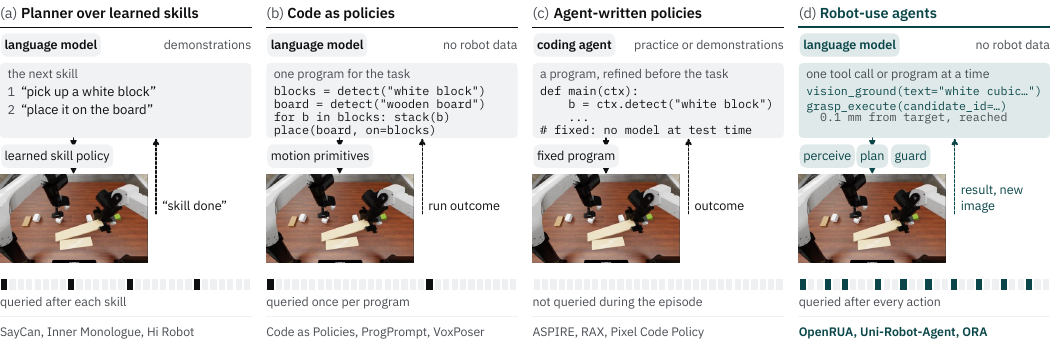}\caption{\textbf{Four ways to use a language model for robot control,} illustrated on the task of building a tower. \emph{(a)}~The model selects the next skill, and a learned policy executes it. \emph{(b)}~The model writes a program for the task, which is then executed. \emph{(c)}~A coding agent refines a program before the task, and the final program runs without the model. \emph{(d)}~The model remains in the loop and selects each action after observing the result of the previous one.}\label{fig:taxonomy}\end{figure*}

\paragraph{From learned policies to robot-use agents.}
Most robot policies today are trained end to end on demonstrations~\citep{aloha,diffusionpolicy,rt1,openx}, as vision-language-action (VLA) models that map images and an instruction to actions~\citep{rt2,openvla,pi0,pi05,gr00t} or as world-action models (WAMs) that also predict future observations~\citep{dreamzero,gigaworld}.
Language models, in contrast, bring general knowledge and reasoning.
Hybrid systems use them to plan over learned policies~\citep{saycan,innermonologue,palme,hirobot} (Figure~\ref{fig:taxonomy}a).
Others let them write programs over perception and control functions~\citep{cap,progprompt,voxposer,rekep} (Figure~\ref{fig:taxonomy}b), which can be refined through practice~\citep{voyager,aspire,rats} (Figure~\ref{fig:taxonomy}c) or derived from demonstrations~\citep{pixelcode}.
RAX~\citep{rax} builds them through online exploration, without demonstrations or hand-engineered primitives.
Coding agents have also been used to develop robot policies, from the simulation and the training data~\citep{cleo} to improvement on real hardware~\citep{enpire} and recovery from failures~\citep{recova}.
In most of these approaches, the model is consulted at a few points of the task or before it starts.
Robot-use agents~\citep{isola,astra-robodojo,astranomy,galbot,sensenova-roborsi} keep the model in the loop throughout the episode, so that it chooses each action after observing the result of the previous one (Figure~\ref{fig:taxonomy}d).

\paragraph{Harnesses for robot-use agents.}
A robot-use agent perceives and acts through its harness, and recent work explores different designs for it.
One direction extends the abilities of the language model with perception tools~\citep{k1} or learned policies: Harness VLA~\citep{rpent} combines analytic primitives with a frozen VLA policy and a memory, and VoLo~\citep{volo} lets the model call and interrupt a learned policy as a tool. Auriga~\citep{auriga} previews each motion before it is executed.
Another direction keeps the harness small and lets the model write more of the solution itself, through the native software interface of the robot~\citep{openrua}, a compact programming interface~\citep{agp,roboharness-zju,roboskills}, or one robot API that is shared across tasks~\citep{hexashell}.
Uni-Robot-Agent~\citep{unirobotagent} provides a modular harness for open-weight models, and other harnesses address humanoid motion~\citep{atlas} and navigation~\citep{asena}.
SpecRUA~\citep{specrua} reduces the latency of such agents through speculation: it predicts and prepares tool calls while the model reasons and the robot moves.

\paragraph{Action interfaces.}
Besides what the model receives, the harness also determines the form in which it acts.
For software tasks, agents act through purpose-built commands~\citep{sweagent} or directly through executable code~\citep{codeact}, and the same choice arises for robots.
PyRUA-Lean~\citep{pyrua} lets the model act through Python programs, CaP-X~\citep{capx} evaluates models with primitives at several levels of abstraction, and further studies compare interfaces for robot-use agents~\citep{justrua,ruibench,manipisa}.

\begin{figure*}[!t]\centering\includegraphics[width=\linewidth]{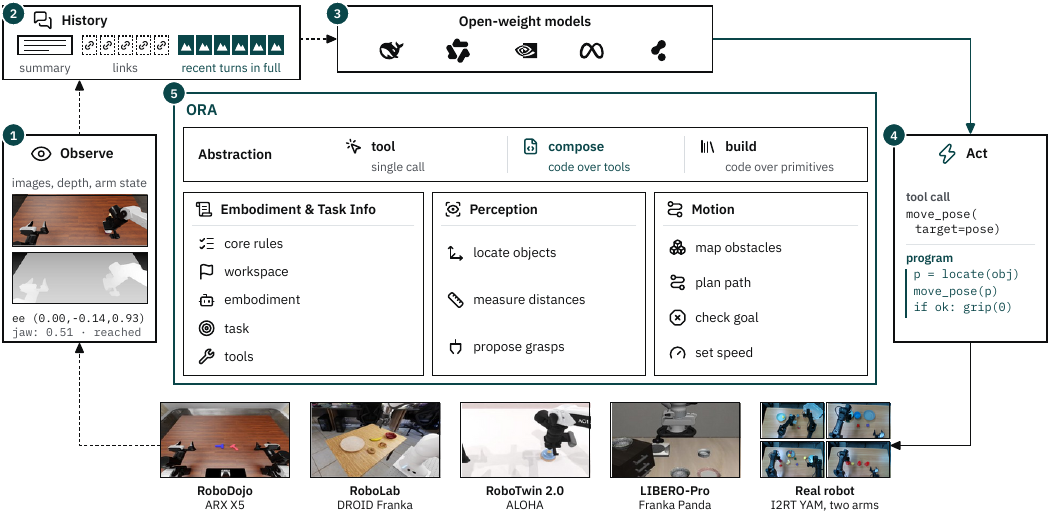}\caption{\textbf{Architecture of \ora{} and one turn of its loop.} (1)~The model observes RGB-D images, the state of the arms, and the result of its last motion. (2)~The history adds the previous turns: recent ones in full, older ones with links to their images, and the oldest as a summary. (3)~An open-weight model reads both and decides on the next step. (4)~It acts through a tool call or a program. (5)~\ora{} determines the form of this action, as single calls (\texttt{tool}), code over tools (\texttt{compose}), or code over primitives (\texttt{build}), and supports the model with three components: Embodiment \& Task Info describes the robot and the goal, Perception locates and measures objects and proposes grasps, and Motion plans and checks each movement. The robot executes the action, and its new state opens the next turn. The same loop runs on four simulated robots and a real one.}\label{fig:overview}\end{figure*}

\begin{figure}[!t]\centering\includegraphics[width=\linewidth]{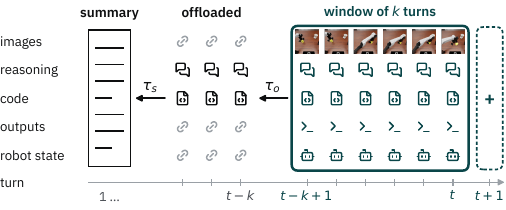}\caption{\textbf{The history as a sliding window.} Every turn adds a column on the right, and the window of the latest $k$ turns moves with it. Once a request exceeds $\tau_o$ tokens, the turns that have left the window are offloaded: their images, long outputs, and robot states move to files and leave a link, while the reasoning and the code stay. Once the history exceeds the share $\tau_s$ of the context window, the oldest turns are merged into a summary. Both steps repeat as the episode continues.}\label{fig:context}\end{figure}

\begin{figure*}[!t]\centering\includegraphics[width=\linewidth]{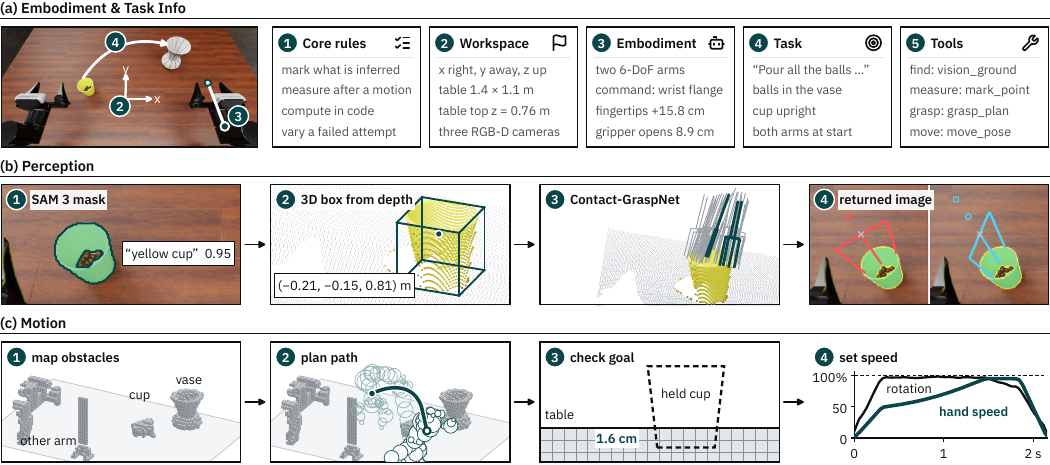}\caption{\textbf{The scaffolding of \ora{} on a pouring task:} the robot has to pour the balls in a yellow cup into a vase. \emph{(a)}~The system prompt consists of five cards. They state how to treat evidence~(1), the coordinate frame and the table~(2), the arm and how far its fingertips lie beyond the commanded point~(3), the goal~(4), and the available tools~(5); the numbers in the image mark what a card describes. \emph{(b)}~Perception locates the cup. SAM~3 segments the object that the model names~(1), depth turns the mask into a 3D box with its center in robot coordinates~(2), Contact-GraspNet proposes grasps, with those shown to the model in teal~(3), and the model receives an image with the grasps drawn in~(4). \emph{(c)}~Motion executes a target pose. The depth cameras yield a map of the obstacles~(1), and the planner moves the arm, represented by spheres, around them~(2). A goal that would push the held cup into the table is refused~(3). The speed along the path is as high as the limits on the rotation and the speed of the hand allow~(4).}\label{fig:perc-motion}\end{figure*}

\paragraph{Open robot-use agents.}
Much of this work relies on frontier models.
For open-weight models, recent work focuses on post-training, for agentic tasks~\citep{agenttuning}, spatial reasoning~\citep{spacetools}, and robot use~\citep{guava,pear,agenticroborl,captain,roboharness-rl,fast-rua-robotera}, while controlled studies examine harness design~\citep{x-harness,controlled-study-skills}.
\ora{} studies the harness for open-weight models, varying what it provides and how the model acts.

\section{\ora{}: Modular Robot-Use Harness}
\label{sec:method}

A harness is the system that connects a language model to its environment: it decides what the model sees and turns the output of the model into actions.
Coding agents pair a model with a harness of files, a shell, and tools~\citep{claudecode,codex,pi}.
On a robot, the model also has to know the body that it controls, locate objects in 3D, and move an arm without collisions.
We call the support that the harness provides for this purpose \emph{scaffolding}, and distinguish two aspects of it.
The \emph{content} of the scaffolding is what the harness provides: information about the embodiment and the task, perception, and motion (Section~\ref{sec:content}).
Its \emph{abstraction} is the level at which the model acts on this content: through single tool calls, through programs over tools, or through programs over low-level primitives (Section~\ref{sec:modes}).

\ora{} implements both as modules around one agent loop (Section~\ref{sec:loop}; Figure~\ref{fig:overview}).
Each module can be removed or exchanged while the others stay the same, so that content and abstraction can be studied separately.

\subsection{Execution Loop}
\label{sec:loop}

At turn $t$, the model $\pi$ receives an observation $o_t = (I_t, D_t, x_t, r_{t-1})$ with the RGB images $I_t$ and depth maps $D_t$ of all cameras, the end-effector pose and gripper opening $x_t$ of each arm, and the result $r_{t-1}$ of the last action.
Given the system prompt $B$ and the history $h_t$, it selects an action $a_t \sim \pi(\cdot \mid B, h_t, o_t)$, which is a tool call or a program, depending on the action interface $A$ (Section~\ref{sec:modes}).
\ora{} executes the action with its perception and motion modules and returns the result $r_t$, which states for every motion whether it reached its goal, stopped early, or was refused before it started, with the reason.
A \emph{decision} is one step in which the model acts on the robot, through a single tool call or a program; it may take several model calls, for example to read an error message.
The loop ends when the task is solved, the model gives up, or its budget of decisions is spent.
Our study changes one element at a time: $B$ and the perception and motion modules in Section~\ref{sec:substrate}, $A$ in Section~\ref{sec:scaffolding}, and $\pi$ in Section~\ref{sec:models}.

\paragraph{History management.}
\label{sec:context}

Images and tool outputs accumulate quickly over a long episode, whereas the reasoning and the code carry the plan of the model.
\ora{} therefore keeps the latest $k$ turns in a sliding window and offloads the data of older turns to files (Figure~\ref{fig:context}).
Inside the window, everything stays in full.
Outside it, images, robot states, and long outputs are replaced by links, while the reasoning and the code are never shortened.
A program can open the files at any time and thus return to an earlier image or output.
Offloading starts when a request exceeds $\tau_o$ tokens and repeats as further turns leave the window.
When the history exceeds the share $\tau_s$ of the context window, short summaries replace the oldest turns.
Between two of these steps, the history only grows at its end, so that the prefix remains valid for prompt caching~\citep{dont-break-cache}.
By default, $k=6$, $\tau_o=100$k, and $\tau_s=60\%$.

\subsection{Scaffolding Content}
\label{sec:content}

\paragraph{Embodiment \& Task Info.}
\label{sec:prompt}
The system prompt $B$ describes the robot, the task, and the available functions in five cards (Figure~\ref{fig:perc-motion}a).
(1)~The core rules state how to treat evidence, for example that positions have to be measured again after a motion.
(2)~The workspace card defines the coordinate frame and the height of the table.
(3)~The embodiment card describes the arm and the point that a motion command refers to. In the example, this point lies at the wrist, 15.8\,cm behind the fingertips, and the model has to account for this distance in every grasp.
(4)~The task card contains the instruction and the required final state: all balls are in the vase, and the cup stands upright.
(5)~The tool card lists the available functions.
A new robot only requires new workspace, embodiment, and tool cards. With them, the same loop runs on RoboDojo~\citep{isaaclab,robodojo} (bimanual ARX~X5), RoboLab~\citep{droid,robolab} (DROID Franka), RoboTwin~2.0~\citep{sapien,aloha,robotwin} (bimanual ALOHA), LIBERO-Pro~\citep{robosuite,libero,liberopro} (Franka Panda), and a physical robot with two I2RT YAM arms.

\paragraph{Perception.}
\label{sec:tools}
Perception turns pixels into positions that the arm can reach (Figure~\ref{fig:perc-motion}b).
(1)~The model names an object or points at it, and SAM~3~\citep{sam3} returns its mask.
(2)~The depth inside the mask gives the points of the object in robot coordinates, and from them its center, size, and height above the table.
(3)~Contact-GraspNet~\citep{cgn} proposes 6-DoF grasps on these points.
(4)~The model receives the numbers and an image with the result drawn in, so that it can verify that the right object was found and choose among the grasps.
Further tools convert between pixels and robot coordinates and check the alignment of the gripper with a target.

\begin{figure*}[!t]\centering\includegraphics[width=\linewidth]{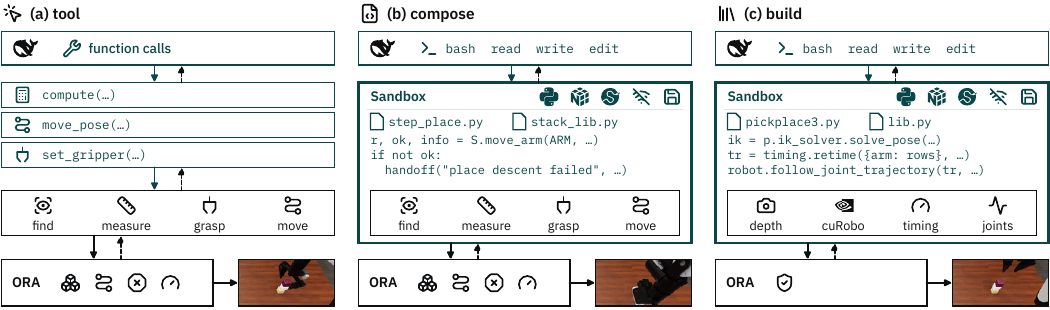}\caption{\textbf{The three action interfaces of \ora{},} shown on the same block-stacking task. From top to bottom: the functions that the model can call, what it writes (teal), the library that this uses, and what \ora{} does before the robot moves. \emph{(a)}~With \texttt{tool}, the model calls one tool at a time, and \ora{} maps the obstacles, plans the path, checks the goal, and sets the speed. \emph{(b)}~With \texttt{compose}, the model has a shell and writes Python programs in a sandbox, which has no network access and keeps its files. The programs use the same tools, combine several of them, and react when one fails (\texttt{move\_arm} is a function that the model wrote around \texttt{move\_pose}); \ora{} plans each motion as in (a). \emph{(c)}~With \texttt{build}, the library contains primitives instead, such as depth maps, the cuRobo planner, and joint trajectories. The model writes its own motion functions, and \ora{} only checks the joint limits and collisions of the arms with themselves, each other, and the table.}\label{fig:modes}\end{figure*}

\paragraph{Motion.}
\label{sec:stack}
The model is not queried while the arm moves, and \tool{move\_pose} therefore prepares each motion in four steps (Figure~\ref{fig:perc-motion}c).
(1)~The depth cameras yield a map of the obstacles in cells of 1\,cm, which includes the other arm but not the moving one.
(2)~cuRobo~\citep{curobo} represents the moving arm by spheres and plans a path on which none of them touches an occupied cell.
(3)~A goal that is out of reach, in collision, or below the table is refused, and the model receives the reason. In the example, it raises the goal by 2\,cm in its next program.
(4)~TOPP-RA~\citep{toppra} and Ruckig~\citep{ruckig} set the speed along the path as high as the limits of the joints and of the hand allow. In the example, the rotation of the hand is the limiting factor first, and its speed later.
During the motion, the arm stops if its joints lag behind their commands.

\subsection{Action Abstraction}
\label{sec:modes}

The action abstraction sets the boundary between what the model decides and what the system carries out~\citep{cap,claude-robotics,guava,capx}.
\ora{} provides three interfaces, which differ in the functions that the model can call, in where its code runs, and in who plans the motion (Figure~\ref{fig:modes}).
\begin{itemize}
\item \textbf{\texttt{tool}:} the model calls the tools of Section~\ref{sec:content} directly, as functions with JSON arguments. It has no shell and no files. Every motion is a separate call, and values pass from one call to the next as text (Figure~\ref{fig:modes}a).
\item \textbf{\texttt{compose} (default):} the model works as a coding agent with four functions, \texttt{bash}, \texttt{read}, \texttt{write}, and \texttt{edit}. Its Python programs run in a sandbox without network access, whose files persist for the whole episode, and import the same tools as a library. One program can locate an object, compute a target, execute several motions, and react to a refusal, and later programs can reuse its functions (Figure~\ref{fig:modes}b).
\item \textbf{\texttt{build}:} the functions and the sandbox are the same, but the library contains primitives instead of tools: depth maps and camera calibration, segmentation, inverse kinematics and path planning with cuRobo, collision checks, and the execution of a joint trajectory. The model writes its own functions for grasping and moving (Figure~\ref{fig:modes}c), and decides which obstacles a path has to avoid, similar to models that make their own tools~\citep{latm}.
\end{itemize}

\begin{figure*}[!t]\centering\includegraphics[width=\linewidth]{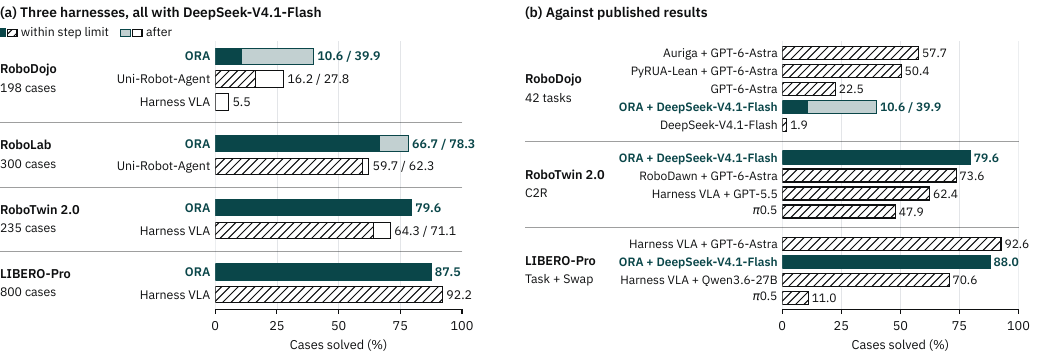}\caption{\textbf{Share of cases solved on four benchmarks.} \emph{(a)}~\ora{}, Uni-Robot-Agent, and Harness VLA with the same model, \model{DeepSeek-V4.1-Flash}, on the same cases. The solid or hatched part of a bar shows the cases solved within the step limit of the simulator, and the light part those solved later within the decision budget of the harness; two numbers give the rate within the limit and the total. For Harness VLA on RoboDojo, the bar shows the total. Harness VLA includes a learned vision-language-action (VLA) policy. \emph{(b)}~\ora{} beside published results~\citep{pi05,robodojo-lb,auriga,pyrua,robodawn,rpent}, on the clean-to-randomized (C2R) setting of RoboTwin~2.0 and the Task and Swap perturbations of LIBERO-Pro. The published RoboDojo results count cases solved within the step limit, and the rows are ordered by this rate.}\label{fig:benchmarks}\end{figure*}

\begin{figure}[!t]\centering\includegraphics[width=\linewidth]{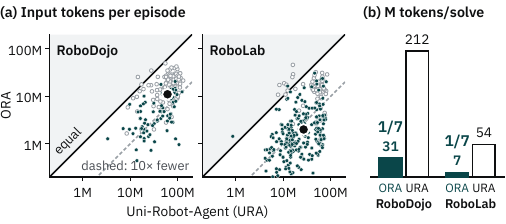}\caption{\textbf{Input tokens of \ora{} and Uni-Robot-Agent (URA)} with \model{DeepSeek-V4.1-Flash} on the cases that both harnesses ran. \emph{(a)}~Each dot is one case, filled if \ora{} solves it; the large dot marks the medians. Below the solid line, \ora{} uses fewer tokens, and on the dashed line one tenth. \emph{(b)}~Tokens of all episodes divided by the number of solved cases, in millions.}\label{fig:tokens}\end{figure}

\begin{figure}[!t]\centering\includegraphics[width=\linewidth]{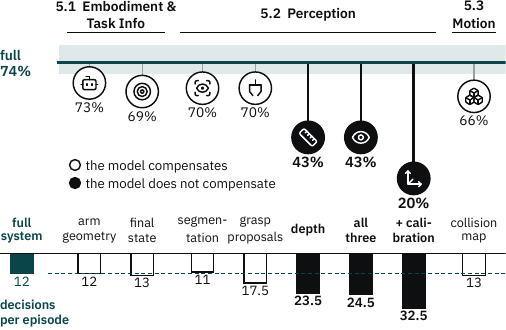}\caption{\textbf{Overview of the scaffolding study.} Each column removes one part of the scaffolding, and the columns are grouped by the component that they belong to. \emph{Embodiment \& Task Info:} without the arm geometry or the description of the final state, the model infers most of what is missing. \emph{Perception:} it replaces segmentation and grasp proposals with its own code, but not depth; removing all three has the same effect as removing depth, and removing the camera calibration as well has the largest effect. \emph{Motion:} without the collision map, the model corrects failed motions during execution. The icons hang at the share of solved cases, below the line and the range of the full system, and the bars show the median number of decisions per episode.}\label{fig:ablations}\end{figure}

\begin{figure*}[!t]\centering\includegraphics[width=\linewidth]{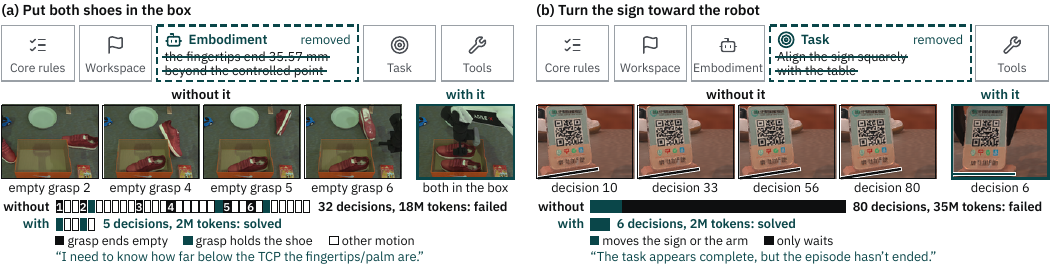}\caption{\textbf{Cost of missing prompt information in two RoboTwin~2.0 tasks.} The top row shows the five cards of the system prompt (Figure~\ref{fig:perc-motion}a) and the sentence that is removed from one of them. Below, frames of the episode without the sentence stand beside the final frame of an episode with the full prompt. In the strips, one cell is one decision; the quotes are the model's own words. \emph{(a)}~Without the length of the fingers, the model does not know how far to reach, and most grasps close without the shoe. \emph{(b)}~Without the description of the final state, the model leaves the sign at an angle to the table (line), considers the task complete, and waits until its budget is spent.}\label{fig:prompt-cases}\end{figure*}

With every interface, motions are executed outside the sandbox, one at a time.
With \texttt{tool} and \texttt{compose}, each motion passes through the four steps of Section~\ref{sec:content}. With \texttt{build}, the program of the model takes over these steps, and \ora{} only checks the joint limits and the collisions of the arms with themselves, each other, and the table.

\section{Benchmark Evaluation}
\label{sec:exp}

We first ask how well an open model performs with \ora{} compared with other harnesses; the following sections then analyze which parts of the harness and which abilities of the model account for the result.
Section~\ref{sec:setup} describes the setup, and Section~\ref{sec:main} compares the share of solved cases and the tokens that they require.
With an open model, \ora{} performs competitively with existing harnesses on all four benchmarks.

\subsection{Experimental Setup}
\label{sec:setup}

We evaluate \ora{} with the \texttt{compose} interface on RoboDojo, RoboLab, RoboTwin~2.0, and LIBERO-Pro.
Unless noted otherwise, all experiments use \model{DeepSeek-V4.1-Flash}~\citep{deepseek} at \texttt{high} reasoning effort, served via vLLM~\citep{vllm} and SGLang~\citep{sglang}.
We compare \ora{} with two harnesses that use the same model and tasks.
Uni-Robot-Agent~\citep{unirobotagent} receives the same depth maps and camera calibration.
Harness VLA~\citep{rpent} additionally uses a VLA policy and, on LIBERO-Pro and RoboTwin~2.0, an exploration memory.

A \emph{case} is one task with one seed or scene layout, and it counts as solved when the official success predicate of the benchmark is met.
We report two rates: the share of cases solved within the step limit of the simulator, and the share solved within the \emph{decision budget} of the harness, since an episode of \ora{} continues after the step limit.
The budget of \ora{} is 80 decisions and 200 model calls, or 200 decisions for \texttt{tool} in the ablations, where a decision contains only one call.

Two differences in the available information matter for the comparisons.
The entries on the RoboDojo leaderboard use color images only, whereas \ora{} also reads depth and the measured gripper opening.
On RoboTwin~2.0, LIBERO-Pro, and RoboLab, the version of \ora{} used for the benchmark results also offers a tool that reports whether the success predicate is met; the ablations do not include it.

The later analyses need many runs per case and use smaller sets of cases.
The ablations in Sections~\ref{sec:substrate} and~\ref{sec:scaffolding} share 30 tasks from RoboTwin~2.0, LIBERO-Pro, and RoboDojo with two instances each, and the comparison of models uses RoboDojo.
Since these sets and the versions of \ora{} differ, absolute solve rates are comparable within an analysis but not between them.

\subsection{Comparison with Prior Harnesses}
\label{sec:main}

Figure~\ref{fig:benchmarks}a compares three harnesses that use the same model.
The harnesses have different strengths.
Within the decision budget, \ora{} obtains the highest rates on RoboDojo, RoboLab, and RoboTwin~2.0.
Harness VLA, which combines the model with a VLA trained on LIBERO and an exploration memory, obtains the highest rate on LIBERO-Pro.

\begin{figure*}[!t]\centering\includegraphics[width=\linewidth]{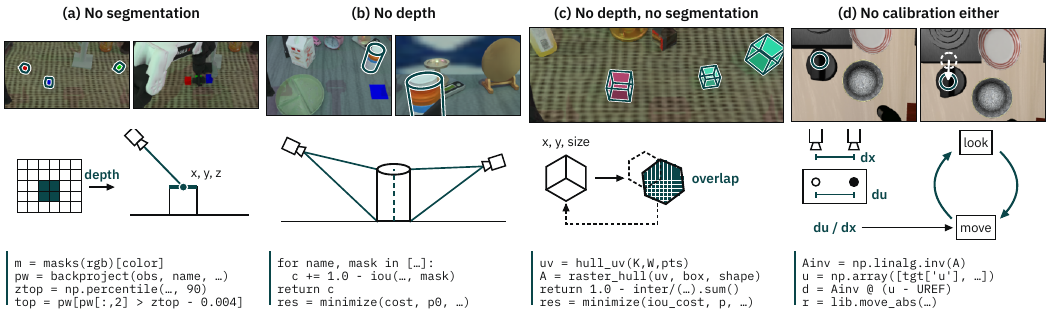}\caption{\textbf{Code that the model writes when perception is removed.} Each column shows one solved episode with its camera images, the computation, and the central lines of the code. \emph{(a)}~Without segmentation, the model selects the pixels of a block by color and reads their depth. \emph{(b)}~Without depth, it locates a bottle by fitting one cylinder to its outlines in two cameras. \emph{(c)}~With neither input, it fits a cube to the colored region of each block. \emph{(d)}~Without calibration, it moves the arm by a known distance $dx$, measures the shift $du$ of a stove knob in the image, and uses their ratio to steer the gripper.}\label{fig:perception-code}\end{figure*}

The comparison on RoboDojo also depends on the step limit of the simulator.
The checks in \ora{}'s programs take simulator steps, so that many cases are solved only after the limit, and Uni-Robot-Agent solves more cases within it (16.2\% against 10.6\%).
On RoboLab, the order is the same by both counts.

Figure~\ref{fig:benchmarks}b places these results beside published ones, many of which use stronger models.
On RoboTwin~2.0, \ora{} with an open model reaches the level of agents with frontier models.
On RoboDojo and LIBERO-Pro, the highest rates are obtained with \model{GPT-6-Astra}.

The harnesses also differ in the number of input tokens.
Over the cases that both harnesses ran, \ora{} uses fewer tokens per episode than Uni-Robot-Agent (Figure~\ref{fig:tokens}a), and therefore also fewer for each solved case (Figure~\ref{fig:tokens}b).
It follows from two design choices.
A program combines several motions and checks, so that an episode requires fewer calls, although each call is longer.
\ora{} also keeps older images as links instead of sending them with every request, and compresses its history less often.

\section{Analysis of Scaffolding Content}
\label{sec:substrate}

This section studies the content of the scaffolding: information about the robot and the task, perception tools, and motion planning with collision checking (Section~\ref{sec:content}).
It asks which of these components the model depends on, and how it behaves when a part is missing.
Figure~\ref{fig:ablations} gives an overview of all settings and their results.

We remove parts of the system prompt (Section~\ref{sec:facts}), the sources of perception (Section~\ref{sec:perception}), and the collision map on which motion planning relies (Section~\ref{sec:motion}).
The model compensates for most of the missing parts by inferring information, writing its own code, or correcting failed motions.
Depth and camera calibration are the exception: without them, it solves far fewer cases and needs more decisions per episode.

\subsection{The Role of Embodiment and Task Information}
\label{sec:facts}

The system prompt describes the robot, including how far the fingertips lie from the point that a command moves, and the goal, including the required final state.
We remove either the geometry of the arm or the description of the final state, and keep the instruction.

The solve rate stays at the level of the full prompt in both conditions (Figure~\ref{fig:ablations}), since the model often recovers the missing information through interaction.
For example, it derives the length of its fingers from a grasp pose that a tool returns.
When it does not recover the information early, its behavior changes.
To place two shoes in a box, the model computes the height of a grasp from the length of its fingers and picks up each shoe at the first attempt; without the length, it searches by trial and error until one shoe lies on its side and can no longer be grasped (Figure~\ref{fig:prompt-cases}a).
To turn a sign toward the robot, the model also has to align it with the table, which only the description of the final state mentions; without the description, it settles for its own reading of the instruction and waits until its budget is used up (Figure~\ref{fig:prompt-cases}b).
In these episodes, one missing sentence leads to failure, although the averages over all tasks hardly change.

\subsection{The Role of Perception}
\label{sec:perception}

Perception turns the name of an object into a position that the arm can reach: \emph{segmentation} finds its pixels, \emph{depth} turns them into 3D points, and \emph{calibration} places the points in the coordinates of the robot.
Grasp proposals build on all three and are absent whenever one of them is removed.
Figure~\ref{fig:perception-code} shows how the model works around each loss with its own code.

Without segmentation, the position of every pixel is still known, and the model only has to select the right ones, for which a color threshold often suffices (Figure~\ref{fig:perception-code}a).
The solve rate remains close to that of the full system, also when only the grasp proposals are missing.

\begin{figure}[!t]\centering\includegraphics[width=\linewidth]{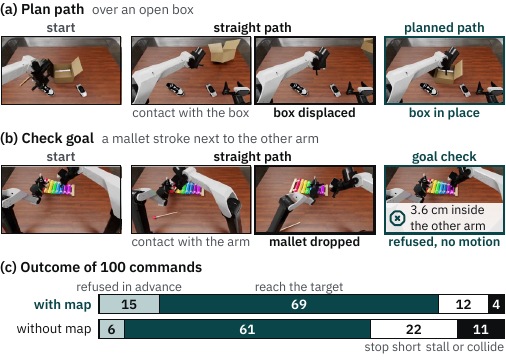}\caption{\textbf{Effect of motion planning and collision checking}, following the steps of Figure~\ref{fig:perc-motion}c. In (a) and (b), one \texttt{move\_pose} command is executed twice from the same state, on a straight path and by \ora{}. \emph{(a)}~The target lies above an open box. The straight path displaces the box, and the planned path passes over its edge. \emph{(b)}~At the target of a stroke, the mallet would intersect the other arm. The straight path leads to a collision, and \ora{} refuses the command and returns the reason. \emph{(c)}~Outcome of 100 commands on LIBERO-Pro with and without the collision map.}\label{fig:motion-analysis}\end{figure}

\begin{figure*}[!t]\centering\includegraphics[width=\linewidth]{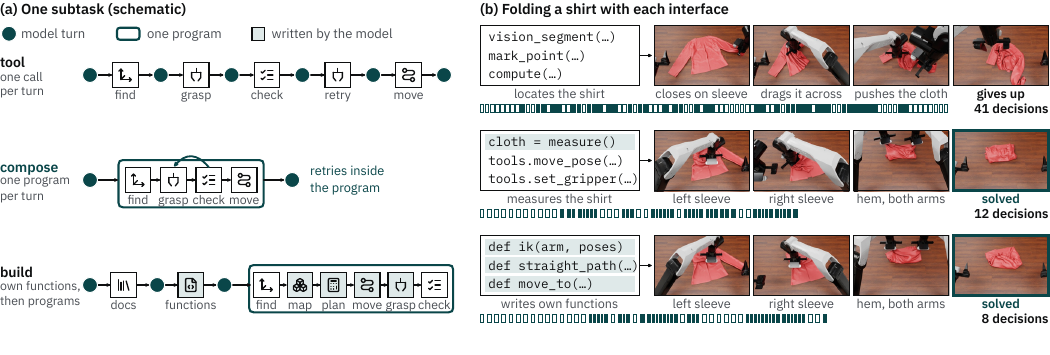}\caption{\textbf{Where the model decides with each interface.} \emph{(a)}~One pick-and-place subtask (schematic). With \texttt{tool}, the result of every step returns to the model, which also decides on a retry. With \texttt{compose}, one program covers the subtask, checks the grasp, and repeats it if necessary. With \texttt{build}, the model first reads the documentation and writes its own functions, which its programs then use to map obstacles, plan, and move. \emph{(b)}~One RoboDojo episode with each interface, from the same initial state (\model{DeepSeek-V4.1-Flash}). The left column shows code or calls from before the first motion, with functions of the model shaded. In the strips, a hollow square is a model call without a motion, and a filled block is one decision, with one square per motion. With \texttt{tool}, the model concludes that its grasps do not hold the cloth, pushes it with closed grippers, and gives up. With \texttt{compose} and \texttt{build}, it folds the sleeves and then lifts the hem with both arms.}\label{fig:decide}\end{figure*}

Without depth, the model still finds the object in the image but has to infer its distance from geometry.
It fits a cylinder to the outlines of a bottle in two cameras, or a cube to the region of a block (Figure~\ref{fig:perception-code}b, c).
Such fits work for simple shapes that are clearly visible, but not in general: the solve rate drops far below that of the full system, and an episode takes about twice as many decisions.
Segmentation does not help here, since a mask identifies an object but not its distance.

Without calibration, an image position no longer corresponds to a position around the robot.
The model then approaches a target in small steps, using the shift in the image after each motion to choose the next one (Figure~\ref{fig:perception-code}d).
This can turn a stove knob but rarely completes a longer task, and the solve rate is the lowest of all settings.
Learned policies depend on the same two inputs: depth improves the spatial understanding of vision-language models~\citep{spatialbot}, and camera extrinsics improve the generalization of policies across viewpoints~\citep{cam-view-invariant}.

\subsection{The Role of Motion Planning and Collision Checking}
\label{sec:motion}

For a motion, the model only names a target pose, and \ora{} maps the obstacles, plans a path, checks the goal, and sets the speed (Section~\ref{sec:stack}).
Figure~\ref{fig:motion-analysis} compares the same commands with and without these steps.
Planning leads the arm over the edge of an open box that a straight path would displace (Figure~\ref{fig:motion-analysis}a).
Checking the goal refuses a stroke that would end inside the other arm, and returns the reason before anything moves (Figure~\ref{fig:motion-analysis}b).
Such constraints are not reliably followed when they are stated only in the prompt~\citep{safe-harness}.

Without the collision map, the model learns about an obstacle only after the arm has reached it.
Fewer commands are refused in advance, and more of them stop short of the target, stall, or collide (Figure~\ref{fig:motion-analysis}c).
The solve rate nevertheless decreases only moderately.
The map also has a cost: it treats every surface as an obstacle and thereby excludes intended contact, such as pressing into cloth.
Section~\ref{sec:scaffolding} studies an interface in which the model controls the map itself.

\section{Analysis of Action Abstraction}
\label{sec:scaffolding}

Section~\ref{sec:substrate} varied the content of the scaffolding.
This section varies its abstraction, and asks at which level the model should decide: on single tool calls, on programs over the same tools, or on programs over low-level primitives.
Figure~\ref{fig:decide} shows how the three interfaces divide the work between the model and its programs.
Within each comparison, the model, the tasks, and the information about them are the same.

\begin{figure}[!t]\centering\includegraphics[width=\linewidth]{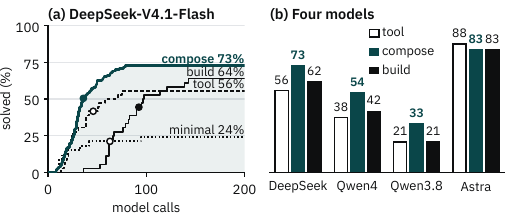}\caption{\textbf{Solve rates of the action interfaces.} \texttt{minimal} provides single calls without perception tools or depth. \emph{(a)}~Share of the ablation cases that \model{DeepSeek-V4.1-Flash} solves within a given number of model calls; dots mark the median episode. Only cases that ran with all interfaces count, so that the rate of \texttt{compose} differs slightly from Figure~\ref{fig:ablations}. \emph{(b)}~Share of the LIBERO-Pro and RoboTwin~2.0 ablation cases that four models solve. For \model{DeepSeek-V4.1-Flash}, \texttt{compose} is the mean over repeated runs.}\label{fig:interface-rates}\end{figure}

We first study how each interface changes the decisions of the model and their outcome (Section~\ref{sec:abstraction}).
We then ask which tasks benefit from more freedom (Section~\ref{sec:freedom}), and finally whether this benefit depends on the model (Section~\ref{sec:model-abstraction}).

Overall, open models act best through short programs over tools.
Control over the primitives helps when a task requires contact that the harness would prevent.
A frontier model performs similarly with every interface.

\subsection{How Each Interface Changes Decisions}
\label{sec:abstraction}

The interfaces differ in how much happens between two decisions.
With \texttt{tool}, every step ends with a decision of the model.
The model reads the result, carries coordinates to the next call as text, and issues a retry itself when a grasp fails.
With \texttt{compose}, one program covers the complete subtask.
It measures the object, grasps it, checks the grasp, and repeats a failed step, and the model decides again only when the program ends.
With \texttt{build}, the model prepares before it acts: it reads the documentation of the primitives and writes its own functions for mapping obstacles, planning, and moving, so that its first motion occurs considerably later.

Figure~\ref{fig:decide}b shows these differences when the model folds a shirt.
With \texttt{tool}, every motion is a separate decision.
The model concludes after several grasps that the cloth is not held, pushes it with closed grippers instead, and gives up.
With \texttt{compose}, it folds one sleeve after the other and then lifts the hem with both arms, in about as many motions but far fewer decisions.
With \texttt{build}, the model first reads the documentation and writes functions for inverse kinematics, straight paths, and checked motions.
It then follows the same plan with them, leaves the shirt out of the collision map when the grippers touch it, and folds the hem in a single program.

The solve rates reflect these differences (Figure~\ref{fig:interface-rates}a).
\texttt{compose} solves the most cases, with about half as many decisions as \texttt{tool} (14 against 27 at the median), because checks and retries no longer require a turn of their own.
\texttt{build} starts slowly and eventually solves more cases than \texttt{tool}, but it needs many more model calls, since the model first has to write what the library of \texttt{compose} already contains.
As a reference, \texttt{minimal} offers single calls without perception tools or depth, and it solves the fewest cases.

\subsection{Where More Freedom Helps}
\label{sec:freedom}

Moving from single calls to programs helps when a task is long.
The tasks of RoboDojo consist of several stages, and with \texttt{tool}, each stage adds a sequence of turns.
\texttt{compose} combines these turns and solves clearly more cases (49\% against 37\%).
A larger budget does not close the gap, since \texttt{tool} recovers only a few of the missing episodes when it receives several times as many decisions.
Programs also have a cost: their checks consume simulator time, and \texttt{tool} leads when only episodes within the step limit are counted (23\% against 19\%).

On RoboTwin~2.0 and LIBERO-Pro, where most tasks are shorter, both interfaces solve about equally many cases over the full benchmarks, and the advantage of programs is their lower token use.
The ablation cases are harder than the average of these benchmarks, and there \texttt{compose} again solves more (Figure~\ref{fig:interface-rates}b).

\begin{figure}[!t]\centering\includegraphics[width=\linewidth]{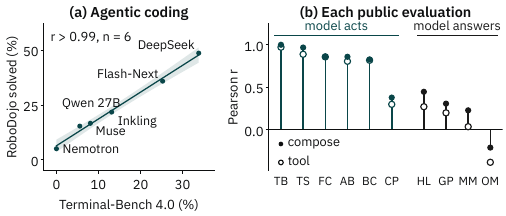}\caption{\textbf{Relation between success on RoboDojo and scores on public benchmarks.} \emph{(a)}~Share of RoboDojo cases that six open models solve with \texttt{compose} against their score on Terminal-Bench~4.0, a benchmark of coding tasks in a terminal, with a linear fit and its 95\% band. \emph{(b)}~Pearson correlation between the RoboDojo solve rate and ten benchmarks, with \texttt{compose} (filled) and \texttt{tool} (open). In the group on the left, the model acts: Terminal-Bench~4.0 (TB), Terminal-Bench-Science (TS), FrontierCode-AA~2.0 (FC), AutomationBench-AA (AB), AA-Briefcase (BC), and CritPt~v2 (CP). In the group on the right, it answers questions: HLE-Diamond (HL), GDP.pdf (GP), MMMU-Pro (MM), and AA-Omniscience (OM). Scores are from Artificial Analysis~\citep{aa}.}\label{fig:ability}\end{figure}

\begin{figure}[!t]\centering\includegraphics[width=\linewidth]{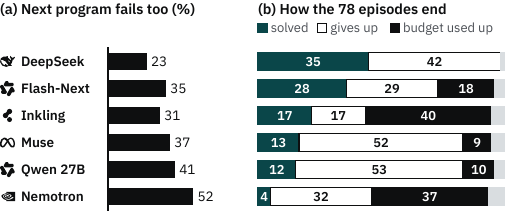}\caption{\textbf{Weaker models fail repeatedly} (RoboDojo, \texttt{compose}). \emph{(a)}~Share of failed programs that are followed by another failed program. \emph{(b)}~Outcome of the 78 episodes of each model: the case is solved, the model gives up, or a budget is used up; the light part covers all other endings.}\label{fig:failures}\end{figure}

Moving from tools to primitives helps when a task requires contact.
The collision map of \ora{} treats every surface as an obstacle, and with \texttt{build}, the model can change this map to suit the task.
To fold clothes, it leaves the cloth out of the map, so that the gripper can press into it.
To fasten a nut, it removes the area around the screw and lowers the nut in small steps.
On other tasks, this freedom mainly adds work.
On RoboDojo, \texttt{build} solves fewer cases than \texttt{compose} overall, but more of them within the step limit.

\subsection{Interfaces Across Models}
\label{sec:model-abstraction}

The benefit of programs is not limited to one model.
Three open models solve the most ablation cases with \texttt{compose} (Figure~\ref{fig:interface-rates}b): \model{DeepSeek-V4.1-Flash} and the smaller \mbox{Qwen4-}\allowbreak\mbox{35B-A3B}~\citep{qwen4-a3b} and \mbox{Qwen3.8-27B}~\citep{qwen38}.
On RoboDojo, five of the six open models solve more cases with \texttt{compose} than with \texttt{tool}, although the gain is small for the weaker ones.
On cases drawn at random from RoboTwin~2.0 and LIBERO-Pro, the two Qwen models solve about equally many with both interfaces, as \model{DeepSeek-V4.1-Flash} does on the full benchmarks.
This suggests that the benefit depends on the length of the task at least as much as on the strength of the model.

\begin{figure*}[!t]\centering\includegraphics[width=\linewidth]{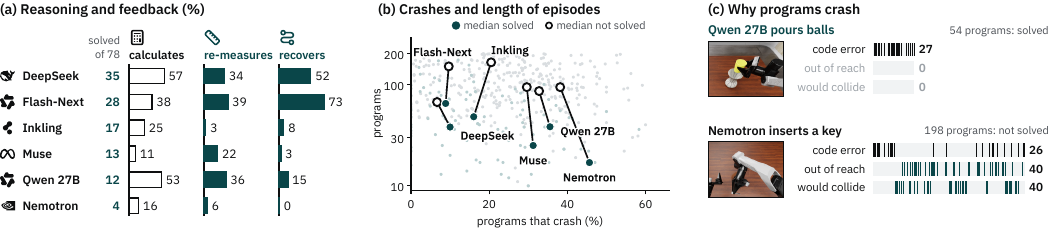}\caption{\textbf{Reasoning, feedback, and program errors of six open models on RoboDojo.} The models write one program per turn (\texttt{compose}) and run the same 78 cases; Figure~\ref{fig:ability} includes further cases for \model{DeepSeek-V4.1-Flash}. \emph{(a)}~Share of model calls whose reasoning contains calculations, share of programs with a motion that measure the scene again afterwards, and share of programs that continue after a refused motion. \emph{(b)}~Each small dot is one episode, placed by the share of its programs that crash and by their number (logarithmic). For each model, a line joins the medians of its solved and unsolved episodes; a few episodes lie outside the axes. \emph{(c)}~Two episodes in which about half of the programs crash. A mark is a program that ends in an error, in the order of execution: an error in the code or in a call, or a refused motion whose pose is out of reach or would cause a collision.}\label{fig:controller}\end{figure*}

\model{GPT-6-Astra} behaves differently.
It solves about as many cases with single calls and with its own primitives as with programs over tools, also on long RoboDojo tasks.
The interface thus matters most for models that do not yet solve these tasks reliably.
Related studies report a similar pattern.
In CaP-X~\citep{capx}, success rises on average as the primitives become more high-level, while a frontier model makes up the difference through feedback over several turns.
In Guava~\citep{guava}, removing the grasping and alignment tools affects a small model relatively more than a frontier model.

\section{Analysis of Model Capabilities}
\label{sec:models}

Sections~\ref{sec:substrate} and~\ref{sec:scaffolding} varied the harness.
This section keeps the harness fixed and asks which abilities of a model matter for operating a robot.

Across six open models, success on RoboDojo is closely related to coding ability and only weakly to visual question answering (Section~\ref{sec:corr}).
The difference between the models becomes visible when a step fails: the programs of the strongest models often handle the failure and continue, whereas those of the other models mostly end in an error (Section~\ref{sec:behavior}).
The effort and the training of a model matter as well.
Reasoning is necessary for the smaller models, but more of it does not always help, and post-training adds to the benefit of the harness (Section~\ref{sec:effort}).

\subsection{Success and General Abilities}
\label{sec:corr}

We give six open-weight models the same prompts and tools: \mbox{DeepSeek-}\allowbreak\mbox{V4.1-Flash}, \model{Qwen3.8-Flash-Next}~\citep{qwen-flash-next}, \model{Inkling-2-Small}~\citep{inkling}, Muse Spark Open~\citep{muse}, \model{Qwen3.8-27B}, and \mbox{Nemotron-3.5-}\allowbreak\mbox{Super-VL}~\citep{nemotron}.
Their solve rates on RoboDojo differ widely, and the order of the models is almost the same with \texttt{tool} and \texttt{compose}.
The differences therefore reflect the models rather than the interface.

Success is closely related to the coding ability of a model.
In Figure~\ref{fig:ability}a, the solve rate grows almost linearly with the score on Terminal-Bench~4.0, where a model completes tasks in a terminal.
Figure~\ref{fig:ability}b extends the comparison to further benchmarks.
The relation is strong for most benchmarks in which the model acts, and weak for those in which it answers visual or knowledge questions.
A likely reason is the division of labor in \ora{}.
The tools handle 3D geometry and collision checking, and the model writes programs, reads their output, and corrects them, much as it does in a terminal.
In the harness of Uni-Robot-Agent~\citep{unirobotagent}, success is instead related more closely to visual question answering, which suggests that the harness influences which abilities matter.

\subsection{Behavior When a Step Fails}
\label{sec:behavior}

The clearest difference between strong and weak models appears when a step does not go as planned.
After a program fails, the next program of \model{DeepSeek-V4.1-Flash} usually works.
Weaker models often fail several times in a row: the next program of \mbox{Nemotron-3.5-}\allowbreak\mbox{Super-VL} fails again in about half of the cases (Figure~\ref{fig:failures}a).
The models also end their unsolved episodes differently (Figure~\ref{fig:failures}b).
\model{DeepSeek-V4.1-Flash}, Muse Spark Open, and \model{Qwen3.8-27B} mostly give up on their own, whereas \model{Inkling-2-Small} and \mbox{Nemotron-3.5-}\allowbreak\mbox{Super-VL} often continue until a budget is used up.

These repeated failures suggest why success is so closely related to agentic coding (Section~\ref{sec:corr}).
Manipulation relies on trial and error: the model acts, observes the outcome, and adjusts the next attempt.
A model whose programs keep failing rarely reaches this stage, since its turns go into programs that do not complete.
Once the harness provides sufficient perception, the ability to write, run, and repair programs is therefore the basis for acting reliably on the robot.

Figure~\ref{fig:controller}a relates this difference to how the models reason and use feedback.
Reasoning alone does not separate them: \model{Qwen3.8-27B} reasons the longest (a median of 3,390 tokens per call, against 2,083 for \model{DeepSeek-V4.1-Flash}) and calculates about as often as \model{DeepSeek-V4.1-Flash}, but solves far fewer cases.
The use of feedback separates them more clearly.
\model{Inkling-2-Small} and \mbox{Nemotron-3.5-}\allowbreak\mbox{Super-VL} rarely measure the scene again after a motion and thus act almost open-loop.
The largest gap appears after a refused motion.
The programs of the two strongest models handle the refusal and continue in at least half of the cases, whereas those of the other models mostly end in an error.

Errors in the programs follow the same pattern.
As Figure~\ref{fig:controller}b shows, the programs of stronger models crash less often.
Within one model, however, the lines are close to vertical: solved and unsolved episodes crash about equally often, and the solved ones are shorter.
A crash is thus not decisive in itself; what matters is whether the model repairs it.
Figure~\ref{fig:controller}c compares two episodes in which about half of the programs crash.
\model{Qwen3.8-27B} makes errors in its own code, but it repairs the code and completes the task.
\mbox{Nemotron-3.5-}\allowbreak\mbox{Super-VL} mostly requests motions that are refused, and it keeps requesting poses that are out of reach or would cause a collision until its budget is used up.

\begin{figure*}[!t]\centering\includegraphics[width=\linewidth]{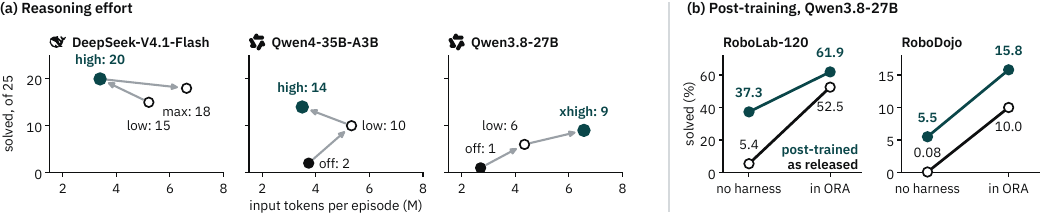}\caption{\textbf{Effect of reasoning effort and of post-training.} \emph{(a)}~Solved cases and median input tokens per episode at each level of reasoning effort, on 25 cases from LIBERO-Pro and RoboTwin~2.0 with \texttt{compose}; arrows point to the next higher level, the filled teal marker is the default, and the black marker is without reasoning. \emph{(b)}~\model{Qwen3.8-27B} as released and after post-training by PEAR~\citep{pear}, without a harness (reported by PEAR) and inside \ora{} with \texttt{tool}. Rates count cases solved within the step limit; for RoboDojo, they are the mean over its five capability dimensions.}\label{fig:ladder}\end{figure*}

\subsection{Reasoning Effort and Post-Training}
\label{sec:effort}

The previous comparisons take each model as it is.
We now ask how much its performance changes when the same model reasons more or less, or when it is trained on robot tasks.

Reasoning is necessary for the smaller models.
When it is disabled, \model{Qwen4-35B-A3B} and \model{Qwen3.8-27B} lose most of their solved cases, low effort recovers a part of them, and higher effort recovers more (Figure~\ref{fig:ladder}a).
For \model{DeepSeek-V4.1-Flash}, the default \texttt{high} effort is the best setting.
With \texttt{low} effort, the model solves fewer cases and also uses more input tokens, since it makes more calls per episode.
With \texttt{max} effort, it uses about twice as many tokens without solving more cases.
On other agentic tasks, higher effort likewise does not consistently preserve what lower effort solves~\citep{reasoning-effort}.

Post-training changes the model rather than its effort.
PEAR~\citep{pear,pear-ckpt} trains \model{Qwen3.8-27B} with reinforcement learning in simulation, which raises the question of whether a trained model still benefits from a harness.
Figure~\ref{fig:ladder}b compares both models with and without \ora{}.
Both \ora{} and post-training improve the base model, and their combination gives the highest rates, so that the two complement each other.
The additional gain from post-training is clear on RoboLab-120 and small on RoboDojo, where both models solve few cases.

\begin{figure}[!t]\centering\includegraphics[width=\linewidth]{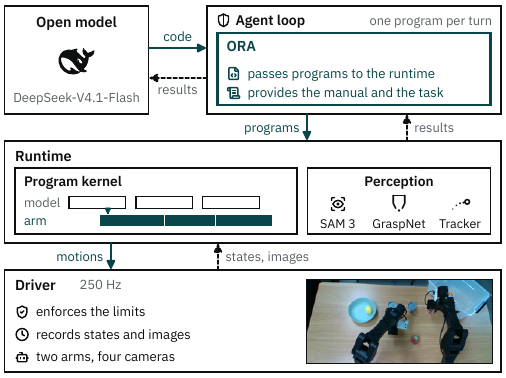}\caption{\textbf{Asynchronous runtime of \ora{} on the real robot.} The three layers run concurrently. The agent loop gives the model a manual of the robot and the task, and the model writes one program per turn. The runtime executes the programs in a kernel that keeps its state between turns, and offers services for segmentation (SAM~3), grasp proposals (Contact-GraspNet), and point tracking. In the timeline, the arm executes queued motions while the model generates the next program. The driver controls both arms, enforces the limits of the robot, and records all joint states and images.}\label{fig:real-system}\end{figure}

\begin{figure*}[!t]\centering\includegraphics[width=\linewidth]{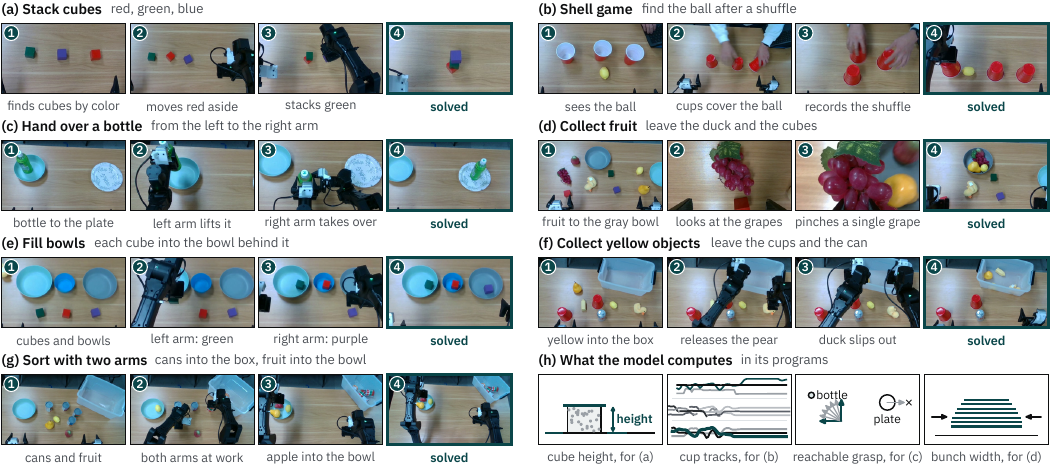}\caption{\textbf{Completed tasks on the real robot.} \emph{(a)}--\emph{(g)}~One episode of each completed task, with camera frames in the order of execution. In~(b), a ball is hidden under one of three cups. In~(d), the bunch of grapes slips from the gripper until the model pinches a single grape. In~(f), the duck slips out of the gripper and is grasped again. \emph{(h)}~Quantities that the model computes in its programs: the height of a cube from two planes in the depth image~(a), the paths of the cups from three trackers, of which only the last keeps all cups apart~(b), the rotation of the receiving gripper until the plate is within reach~(c), and the width of the bunch of grapes at several heights~(d).}\label{fig:real-cases}\end{figure*}

\section{Real-Robot Deployment}
\label{sec:real}

In simulation, an open model writes part of its own perception (Section~\ref{sec:substrate}) and handles long tasks through programs (Section~\ref{sec:scaffolding}).
This section asks whether the same behaviors appear on a physical robot, where the scene does not wait for the model.
We deploy \ora{} on a two-arm robot with the same model, \model{DeepSeek-V4.1-Flash}, at \texttt{low} reasoning effort, and it again writes one program per turn.

A physical robot requires a runtime that separates inference from execution (Section~\ref{sec:real-setup}).
With this runtime, the model again writes its own perception and revises its plans, although many tasks remain unsolved (Section~\ref{sec:real-cases}).
The speed of execution depends on how the programs use the robot as well as on inference (Section~\ref{sec:real-time}).

\subsection{Asynchronous Runtime}
\label{sec:real-setup}

The robot consists of two 6-DoF I2RT YAM arms with parallel grippers, observed by four calibrated RGB-D cameras, two fixed and two mounted on the wrists.
A simulator advances only when the model acts, whereas a physical scene keeps changing while the model reasons.
\ora{} therefore separates inference from execution.
The runtime builds mainly on the asynchronous design of \citet{realtime-rua}, in which the robot executes queued actions while the model plans the next ones, and consists of three concurrent layers (Figure~\ref{fig:real-system}).

The agent loop is that of Section~\ref{sec:loop}, with a lighter scaffolding: a single hardware manual provides the embodiment information, and perception consists of general services that the model composes in its own code.
Its programs run in a kernel that persists across turns, where a motion can be awaited or placed in a queue that continues while the model generates the next program.
Below the kernel, a driver controls both arms at 250\,Hz.
It enforces the workspace limits and a minimum distance between the arms, and it records all joint states and camera images, which later programs can read back.

\subsection{Real-World Behaviors}
\label{sec:real-cases}

We give the robot a range of tabletop tasks in natural language. The model completes several of them, although most attempts do not succeed.
It sorts objects by category with two arms, collects fruit while leaving other objects in place, stacks cubes in a given color order, and follows a ball through a shell game.
Tasks such as opening a drawer or hanging a mug remain unsolved.
Figure~\ref{fig:real-cases} shows one episode of each completed task and, in (h), what the model computes in four of them.

In some of them, the model writes its own perception, as it does in simulation when segmentation is missing (Section~\ref{sec:perception}).
To stack cubes, it calls no vision service: it finds each cube by color, measures its height from depth, and corrects its grasp with the measured gripper pose (Figure~\ref{fig:real-cases}a).
In the shell game, the hands of the operator hide the cups during the shuffle (Figure~\ref{fig:real-cases}b).
The model replays the recorded frames, where a point tracker and its own color tracker both lose the cups, and then writes a third tracker that segments every frame and links the cups over time.

\begin{figure}[!t]\centering\includegraphics[width=\linewidth]{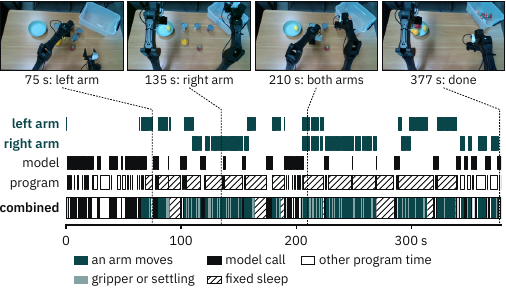}\caption{\textbf{Time use in one episode on the real robot}, in which two arms sort objects. The rows show when each arm moves, when the model generates, and when a program runs. The combined bar assigns every moment to one use.}\label{fig:real-time}\end{figure}

The model also checks its plans and revises them when they do not work.
Before it hands a bottle from one arm to the other, it tests whether the receiving arm can reach the plate with the planned grasp, and turns the gripper when the test fails (Figure~\ref{fig:real-cases}c).
When its grasps on a bunch of grapes slip repeatedly, it looks closer with the wrist camera, picks out a single grape, and lifts the whole bunch by it (Figure~\ref{fig:real-cases}d).
When a toy duck slips out of the gripper on the way to the box, it grasps the duck again (Figure~\ref{fig:real-cases}f).

\subsection{Latency Analysis}
\label{sec:real-time}

Most completed episodes take a few minutes, and the arms are stationary for more than half of that time (Figure~\ref{fig:real-time}).
Model inference accounts for less than half of the stationary time.
Much of the rest comes from how the programs use the robot: they close the gripper and let each motion settle before the next one starts, and in longer episodes they often wait for a fixed duration that outlasts the motion.

Execution speed is thus limited by the programs as well as by inference.
The queue of the runtime could hide inference behind motion, but in tests on a simulated twin of the robot the model did not use it.
Besides faster inference, two changes could shorten the episodes: programs that resume as soon as a motion completes, and models that plan the next step while the robot is moving.

\section{Conclusion}
\label{sec:conclusion}

We present \ora{}, an open robot-use harness that separates what the harness provides from how the model acts, and use it to study open models as robot-use agents.
The results suggest a division of labor.
A harness should first supply what the model cannot derive, namely depth and the calibration of the cameras.
Processing these measurements, such as finding an object or choosing a grasp, can be left to the model, which writes the code when no tool exists.
Short programs over tools match this division, since they let the model control a complete subtask while the harness plans and checks each motion.

Two limitations remain.
First, the capability of open models is still limited.
With the same harness, they solve fewer cases than a frontier model, and the weaker ones often fail repeatedly without recovering.
Second, execution on the physical robot still contains much idle time: both arms are stationary for more than half of the task, while the model reasons or its programs wait.

These limitations point to two directions.
The first is post-training, for example with reinforcement learning, for which a harness provides a warm start: an open model that already solves part of the tasks yields successful episodes from the beginning, and training can focus on recovery from failed steps.
The second is asynchronous environments in which time passes while the model reasons, so that a model can learn to be aware of time, plan ahead during motion, and reduce idle time.
We release \ora{} and all episode traces to support this work.

\section*{Acknowledgements}
We thank Nan Xue, Chunyang Li, and Runyu Lu for helpful discussions.

\begingroup
\small
\setlength{\bibsep}{3pt plus 1pt}
\bibliographystyle{plainnat}
\bibliography{refs}
\endgroup

\end{document}